\RequirePackage[T1]{fontenc}
\documentclass[letterpaper,journal]{IEEEtran}
\usepackage{amsmath,amssymb,graphicx}
\newtheorem{theorem}{Theorem}
\newtheorem{proposition}{Proposition}
\newtheorem{assumption}{Assumption}
\newcommand{\R}{\mathbb R}
\newcommand{\G}{\mathrm{SO}(3)}
\newcommand{\M}{\mathcal M}
\newcommand{\E}{\mathbb E}
\newcommand{\KL}{\mathrm{KL}}
\newcommand{\Exp}{\operatorname{Exp}}
\newcommand{\sg}{\operatorname{sg}}
\newcommand{\norm}[1]{\lVert #1\rVert}
\newcommand{\op}[1]{\mathcal L_{#1}}
\begin{document}
\title{Trust-Region Q-Adjoint Matching on Product Manifolds for Generative Reinforcement Learning}
\author{Wuhao~Wang, Aoxiang~Liu, and Zhiyong~Chen%
\thanks{Wuhao Wang and Zhiyong Chen are with the School of Engineering, The University of Newcastle, University Drive, Callaghan, NSW 2308, Australia.}%
\thanks{Aoxiang Liu is with the School of Automation, Central South University, 932 Lushan South Road, Changsha, Hunan 410083, China.}%
\thanks{Corresponding author: Zhiyong Chen (\mbox{zhiyong.chen@newcastle.edu.au}).}}
\markboth{Preprint}{Trust-Region Q-Adjoint Matching on Product Manifolds}
\maketitle
\begin{abstract}
With Riemannian flow matching, a vision--language--action policy can learn end-effector rotations directly on the rotation group. Improving such a policy through reinforcement learning requires a way to use its rotational flow as the reference for critic-guided updates. Direct application of Euclidean Q-adjoint matching poses two difficulties. Its Gaussian sampling rule depends on the probability path used during training, and its backward equation omits the rotation of the frame in which angular velocities are expressed. In this article, we extend trust-region Q-adjoint matching to products of Euclidean spaces and three-dimensional rotation groups. We construct a joint Gaussian and heat-kernel path and derive a lean adjoint that accounts for frame motion through a Lie bracket. Under regularity and support assumptions, we prove that the entropy-regularized optimal drift is the unique stationary drift of the continuous lean update in function space. For finite-step sampling, we derive the control derivative and a computable upper bound on path relative entropy.
\end{abstract}
\begin{IEEEkeywords}
Adjoint matching, flow matching, generative policies, reinforcement learning, rotation groups.
\end{IEEEkeywords}
\section{Introduction}
\IEEEPARstart{V}{ision}--language--action (VLA) models such as $\pi_0$~\cite{pi0} and $\pi_{0.5}$~\cite{pi05} use flow matching to generate continuous robot actions from visual observations and language instructions. In end-effector control, a single command typically specifies a translation, a rotation, and a gripper command. These components enter the same policy output but have different geometric properties. Translations can be added in a vector space, whereas successive rotations compose on $\G$. This distinction affects both how a policy learns from demonstrations and how it can subsequently be improved with a reward signal.

Riemannian flow matching (RFM)~\cite{rfm} provides a way to incorporate the geometry of the action space into behavior cloning (BC). It trains a velocity field tangent to the manifold along a prescribed probability path. Prior work has used this approach to learn robot motions and visuomotor policies from demonstrations~\cite{rfmp,fastRfmp}.

Behavior cloning estimates which actions an expert would take in a given context. An action-value function can additionally distinguish actions according to their expected return. Q-learning with adjoint matching (QAM)~\cite{qam} uses this information to improve a pretrained flow policy. Building on adjoint matching~\cite{am}, QAM generates an action with the candidate policy, evaluates the critic gradient at that action, and propagates the gradient backward using a frozen behavior policy. Trust-region Q-adjoint matching (TRQAM)~\cite{trqam} controls the departure from this reference through a budget on path relative entropy. For an RFM policy, the natural reference is itself a flow on the action manifold. The question is how to use this reference in both the forward sampling process and the backward adjoint calculation.

Two properties of Euclidean QAM make a direct application problematic. First, the Gaussian interpolation used to train the Euclidean policy gives a specific relation between the learned velocity and the drift of a stochastic sampler. This relation allows QAM to use the pretrained velocity without estimating a separate marginal score. A rotational velocity learned by RFM describes motion along its own probability path. Applying the Euclidean drift formula to the coordinates of a rotation provides no assurance that the sampler reproduces the reference action distribution. A trust region around the resulting sampler could therefore constrain the actor relative to a different policy from the one learned by BC.

Second, the lean adjoint in Euclidean QAM propagates a terminal gradient through the input Jacobian of the reference drift. On $\G$, the components of an angular perturbation are often expressed in a frame attached to the end effector. Even a constant body angular velocity rotates that frame while its component Jacobian is zero. Ignoring the frame motion can therefore assign an incorrect direction to a critic update. This difficulty remains even if all sampled actions are valid rotations.

In this article, we develop TRQAM on $\R^n\times\G^m$ for critic-guided improvement of generative policies. We specify a probability path that can be used both to fit the behavior policy and to construct its stochastic realization. We then derive the transport of the critic gradient along candidate trajectories. The resulting update uses the reference input derivative together with a Lie-bracket term that accounts for the changing body frame. Our main contributions are summarized as follows.
\begin{itemize}
\item We construct a joint Gaussian and rotational heat-kernel path for critic-guided improvement. We establish its limiting endpoint independence and identify the initial normalization required when sampling starts at a positive time.
\item We derive a lean adjoint on the product space and prove that its conditional mean at the optimal drift equals the intrinsic value gradient. A uniqueness argument gives the converse for stationary drifts in a regular function class.
\item We derive the finite-step control derivative and an upper bound on the relative entropy of the heat-kernel transitions. We prove that the resulting lean update and the full derivative of the bound-based objective have the same stationary set for freely parameterized stepwise drifts.
\end{itemize}
Section~\ref{sec:related} reviews related work. Sections~\ref{sec:problem} and~\ref{sec:lean} develop the continuous formulation and its adjoint. Section~\ref{sec:grid} derives the finite-step algorithm.

\section{Related Work}\label{sec:related}
\subsection{Generative Policies and Trust Regions}
Diffusion Policy~\cite{chi} conditions action generation on visual observations and executes a prefix of the generated sequence. Action chunking~\cite{act} provides a way of modeling dependencies among successive commands. In a VLA policy, the visual and language inputs determine the context, while the chunk length determines the number of action factors. We allow the drift of any one command to depend on the entire chunk. The same development applies to a policy conditioned directly on the state.

Trust-region policy optimization~\cite{trpo} controls the discrepancy between policies in an environment. In TRQAM~\cite{trqam}, the relevant path consists of the latent states used to generate a single policy output. Its relative entropy bounds the discrepancy between the output distributions by data processing. A bound for the generation process alone supplies no control over changes in the distribution of observations visited by the robot.

\subsection{Adjoint Matching for Policy Improvement}
Domingo-Enrich et al.~\cite{am} identified the role of a memoryless stochastic process in reward fine-tuning. QAM~\cite{qam} uses a learned critic to supply the terminal reward, and TRQAM~\cite{trqam} adapts the strength of the regularization. We retain this policy-improvement problem and isolate the part that depends on action geometry. In particular, freezing the reference parameters still permits differentiation of its output with respect to the current action. On a rotation group this derivative must be combined with transport of the perturbation between body frames.

Domingo-Enrich and Han~\cite{smp} related adjoint matching to the stochastic maximum principle and characterized lean matching for state-independent diffusion. In matrix coordinates the spatial noise of a rotating body depends on the rotation. We exploit the commutation of left and right translations to recover an ordinary first variation in a moving frame. This calculation also specifies which terms survive when the actor Jacobian is removed.

\subsection{Generative Modeling on Manifolds}
Flow matching~\cite{flow} and stochastic interpolants~\cite{interpolants} relate conditional constructions to marginal dynamics. Riemannian flow matching~\cite{rfm} extends conditional vector-field regression to manifolds. Riemannian score models~\cite{riemann} and diffusion models on rigid motions~\cite{yim} use intrinsic diffusions to generate structured data. In robotics, diffusion models on rigid motions have also been used to construct costs for grasp and motion optimization~\cite{urain}. We use the rotational heat kernel to meet a further requirement of policy improvement. The reverse process must admit a terminal reward tilt for which the conditional lean target can be identified with the value gradient. We make use of the bi-invariant metric and the commuting body and spatial frames of $\G$. Extensions to general manifolds would require corresponding transport identities.

Mosso et al.~\cite{bridge} studied adjoint Schroedinger bridges for sampling from Boltzmann distributions on compact embedded manifolds. Our target is a policy conditional on an observation, with a prescribed reference path law and a budget on its change. The Euclidean factors can be noncompact. The product structure makes it possible to treat their linear damping exactly while evaluating the entropy cost of the rotational steps separately.
\section{Problem Formulation and Probability Path}\label{sec:problem}
\subsection{Conditional Policy Improvement}
Let $o$ denote a state, an observation history, or an encoded visual and language context. We fix its training distribution $d_o$ and hold the critic $Q(o,\cdot)$ and reference $\beta$ fixed throughout an improvement problem. A policy generates $X_1$ through a process $X_t$ in generative time $t$. A single $X_1$ may describe several environment steps. For a law $P$ of this process, we consider
\begin{equation}\label{eq:problem}
\begin{aligned}
\min_P\quad &-\E_{o\sim d_o}\E_{P(\cdot|o)} Q(o,X_1)\\
\text{subject to}\quad &\E_{o\sim d_o}\KL(P(\cdot|o)\|P_\beta(\cdot|o))\leq\delta .
\end{aligned}
\end{equation}
We take $\delta>0$ and suppress $o$ unless averaging over contexts. The law space has a prescribed common initial distribution on $[\epsilon,1]$, $\epsilon>0$, or the limiting entrance defined below. We first analyze the penalized problem at a fixed multiplier $\lambda>0$.

Write $X=(x,R_1,\ldots,R_m)\in\M=\R^n\times\G^m$. For example, a sequence of $N$ commands with a position, an orientation, and a scalar gripper signal per end effector gives $n=4N,m=N$ for one arm and $n=8N,m=2N$ for two. Storing the first two columns of each rotation~\cite{zhou} gives $n+6m$ network inputs. The tangent dimension is $d=n+3m$. A deterministic injective encoding preserves relative entropy. Decoding or retaining only an executed prefix can reduce it.

Let $\widehat u v=u\times v$ and $\Exp(u)=\exp(\widehat u)$. We use Lebesgue measure times normalized Haar measure and the metric $\langle R\widehat u,R\widehat v\rangle=u^\top v$. The corresponding group distance $d_G(R,S)$ is the principal rotation angle of $R^\top S$. Define body and spatial fields by $E_i(R)=R\widehat e_i$ and $F_i(R)=\widehat e_i R$, respectively. The list $D_i$ consists of Euclidean derivatives and all body fields. Write $Df=(D_i f)_i$, $(J_b)_{ji}=D_i b_j$, and $\Delta=\sum_iD_i^2$. The operator $C(b)$ vanishes on the Euclidean block and maps $u_j$ to $b_j\times u_j$ on rotation $j$. Thus $C(b)^\top=-C(b)$. The Jacobian $J_b$ retains dependencies across all blocks and time indices of the action.

\begin{assumption}\label{as:reg}
The reference endpoint $\pi_\beta$ has a smooth positive density and $Q\in C_b^3(\M)$. On each $[\epsilon,1]$, drifts are continuous in time, twice continuously differentiable in state with bounded derivatives, and of at most linear growth. We assume unique nonexplosive dynamics, positive interior densities, uniqueness of the forward equations, and integrable domination for the differentiations used below. For entropy identities we require a true Girsanov exponential and finite controlled energy. For instance, a smooth bounded $w$ in $B-B_\beta=\nu^2 w$ suffices for these two requirements on finite intervals.
\end{assumption}
The population reference in our analysis has the velocity associated with the following path. A trained network approximates this condition. A concrete regular endpoint class is a standard Gaussian times Haar density multiplied by a normalized $C_b^4$ factor bounded above and away from zero. Conditioning the base Gaussian on $x$ gives an affine mean with state-independent covariance. The rotational conditional law is a translated heat kernel. Differentiating the factor under these conditional laws bounds the derivatives of the log-density correction on finite intervals.

\subsection{A Joint Gaussian and Heat-Kernel Path}
Let $k_s$ be the heat kernel of $\Delta_G/2$ at the identity, with density relative to normalized Haar measure. For a terminal action $A=(a,S_1,\ldots,S_m)\sim\pi$, define
\begin{align}
\nu^2(t)&=2(1-t)/t, \quad H(t)=2(t-1-\log t),\label{eq:schedule}\\
q_t(X|A)&=\varphi_{(1-t)^2 I}(x-ta)\prod_{j=1}^m k_{H(t)}(R_j^\top S_j),\label{eq:path}
\end{align}
where $\varphi_\Sigma$ denotes a centered Gaussian of covariance $\Sigma$. Write $\rho_{\pi,t}=\int q_t(\cdot|A)\pi(dA)$. The joint endpoint distribution retains action dependencies even though the conditional noises are independent. The relation $H'=-\nu^2$ gives the same instantaneous variance rate in all tangent directions.

For $0<t<1$, draw $x=ta+(1-t)z$ with $z$ standard Gaussian. Define the conditional velocity labels
\begin{equation}\label{eq:labels}
u_E=a-z,\qquad u_j=\tfrac12\nu^2D_{R_j}\log k_{H(t)}(R_j^\top S_j).
\end{equation}
Here $D_{R_j}$ differentiates with respect to the current rotation. A reference network minimizes the expected squared tangent error $\E\norm{v(X,t)-u}^2$ at each time, or its integral with a positive time weight giving a finite second moment. Only the conditional kernel is needed for the labels. Define $c=(x/t,0)$ and
\begin{equation}\label{eq:velocity}
v_\pi=\E[u|X_t=X]=c+\tfrac12\nu^2 D\log\rho_{\pi,t}.
\end{equation}
The generative drift is $B_\pi=2v_\pi-c$. We use the same conversion for the actor $B_\theta=2v_\theta-c$. It avoids a separate marginal score network.

The choice of reference matters when starting from a BC checkpoint. If the policy was trained with~\eqref{eq:path} and~\eqref{eq:labels}, its learned velocity can serve as an approximation to $v_\beta$. For a policy trained on another RFM path, such as shortest-geodesic interpolation, one option is to initialize from the checkpoint and fit~\eqref{eq:labels} on the demonstrations before freezing the reference. The trust region then applies to the adapted reference. Direct reuse of a different path would require establishing its own velocity-to-drift relation and entrance property.

\subsection{Stochastic Realization and Endpoint Independence}
For drift $B$, we use independent Brownian motions and spatial Stratonovich noise on each rotation,
\begin{align}
dx&=B_E\,dt+\nu\,dW_E,\nonumber\\
dR_j&=R_j\widehat B_j\,dt+\nu\sum_i\widehat e_i R_j\circ dW_{ji}.\label{eq:sde}
\end{align}
The generator is $\op B=B\cdot D+\nu^2\Delta/2$. Body noise gives the same generator by bi-invariance. Fixing spatial increments is useful for differentiating a sample path, as shown in Section~\ref{sec:lean}.

\begin{proposition}\label{prop:path}
For the matched velocity~\eqref{eq:velocity}, the ordinary differential equation (ODE) with velocity $v_\pi$ and the diffusion~\eqref{eq:sde} with $B_\pi$ have the same marginals $\rho_{\pi,t}$ when started at $\rho_{\pi,\epsilon}$. For the reverse corruption process, the conditional law of $X_1$ given $X_t=X$ converges in total variation to $\pi$ for each fixed $X$ as $t\downarrow0$. The pair $(X_t,X_1)$ converges in total variation to $\rho_0\otimes\pi$, where $\rho_0$ is standard Gaussian times independent Haar laws.
\end{proposition}
Appendix~\ref{app:path} proves the proposition. This endpoint independence is the memoryless property used in adjoint matching. The integral of $\nu^2$ diverges at zero, so the limiting entrance describes a process on $(0,1]$. Initializing with $\rho_0$ at $\epsilon$ approximates the matched law. Moreover, an arbitrary actor has probability-flow velocity $B_\theta-\nu^2D\log\rho_{\theta,t}/2$ for its actual density $\rho_{\theta,t}$. Equality with $v_\theta$ requires additional consistency. Consequently a path entropy budget for stochastic sampling alone gives no such guarantee for a deterministic implementation.

\section{Trust-Region Improvement With Body Adjoints}\label{sec:lean}
\subsection{Entropy-Regularized Policy Improvement}
Let $P_B$ denote the law of~\eqref{eq:sde}, $\Delta B=B-B_\beta$, and $\kappa=\nu^2/\lambda$. For common initialization, the path relative entropy and the penalized cost are
\begin{align}
\KL(P_B\|P_\beta)&=\tfrac12\E_B\int_\epsilon^1\frac{\norm{\Delta B}^2}{\nu^2}\,dt,\label{eq:entropy}\\
J_\lambda(B)&=\E_B\left[-Q(X_1)+\int_\epsilon^1\ell_B\,dt\right].\label{eq:cost}
\end{align}
Here $\ell_B=\norm{\Delta B}^2/(2\kappa)$. Define $g=\exp(Q/\lambda)$, $\psi(X,t)=\E_\beta[g(X_1)|X_t=X]$, and $V=-\lambda\log\psi$. We abbreviate $\op{B_\beta}$ as $\op\beta$.
\begin{theorem}\label{th:tilt}
Under Assumption~\ref{as:reg}, with a classical backward solution and admissible optimal feedback, the unique minimizing law for a fixed finite initialization has density $g(X_1)/\psi(X_\epsilon,\epsilon)$ relative to $P_\beta$. Its drift and value satisfy
\begin{align}
B^*&=B_\beta-\kappa DV,\label{eq:opt}\\
(\partial_t+\op\beta)V&=\tfrac12\kappa\norm{DV}^2,\qquad V(\cdot,1)=-Q.\label{eq:hjb}
\end{align}
For the matched limiting entrance, the optimal law has density $g(X_1)/Z$ with $Z=\int g\,d\pi_\beta$. Its endpoint is $\pi^*=g\pi_\beta/Z$, its drift is $2v_{\pi^*}-c$, and its path relative entropy equals $\KL(\pi^*\|\pi_\beta)$.
\end{theorem}
The finite normalization preserves the initial marginal. The global normalization instead preserves the conditional corruption process given the endpoint. Appendix~\ref{app:tilt} establishes both results and their limiting relation.

\subsection{From Euclidean QAM to Rotational Actions}
The role of the reference can be seen by specializing to $m=0$. In the notation of Li and Levine~\cite[App.~G, eqs.~(91)--(98)]{qam}, the Euclidean noise schedule is $\nu$, the reference drift is $2v_\beta-x/t$, and the terminal cost is $-\tau Q$. Dividing~\eqref{eq:cost} by $\lambda$ gives this reward scaling with $\tau=1/\lambda$. If $a$ denotes the adjoint for the unscaled terminal cost $-Q$, the corresponding scaled adjoint is $a/\lambda$. Thus the regression residual in the scaled problem is
\begin{equation*}
\frac{2(v_\theta-v_\beta)}{\nu}+\frac{\nu}{\lambda}a
=\frac{1}{\sqrt{\lambda}}\left(\frac{\Delta B}{\sqrt\kappa}+\sqrt\kappa\,a\right).
\end{equation*}
For fixed $\lambda$ the positive factor leaves the zeros of the local update unchanged. The candidate rollout and the reference input derivative follow the division of roles in~\cite[Alg.~1]{qam}.

The critical-point result in~\cite[Prop.~1]{qam} uses a Euclidean derivative. To see the additional requirement on $\G$, let $b$ be constant, $D_h=\Exp(hb)$, and fix any spatial noise factor $N$. Conjugation gives the exact identity
\begin{equation}\label{eq:transport}
 NR\Exp(\eta)D_h=NRD_h\Exp(D_h^\top\eta).
\end{equation}
If the terminal body covector is $p$, its pairing with the transported variation is $p^\top D_h^\top\eta=(D_hp)^\top\eta$. Hence the backward map is $p\mapsto D_hp$ even when $J_b=0$. For $hb=\pi e_3/2$ and $p=e_2$, a perturbation along $e_1$ has derivative $-1$. Propagating $p$ unchanged gives zero. This example motivates the transport term below and fixes its sign.

\subsection{Full and Lean Backward Equations}
We first identify the exact derivative of~\eqref{eq:cost}. Fix the spatial Brownian paths and write a perturbation as $\delta R=R\widehat\eta$ on each rotation. For an additive drift variation $f$, the joint tangent variation satisfies
\begin{equation}\label{eq:variation}
\dot\eta=(J_B-C(B))\eta+f,\qquad \eta_\epsilon=0.
\end{equation}
The spatial noise multiplies both $R$ and $\delta R$ from the left and cancels in the body variation. The two orders of multiplication of $\widehat B$ and $\widehat\eta$ leave the term $-C(B)\eta$. With $A_b=J_b^\top+C(b)$, the full covector $p$ satisfies
\begin{align}
\dot p&=-A_B p-D\ell_B,\qquad p_1=-DQ(X_1),\label{eq:full}\\
\nabla_\theta J_\lambda&=\E_\theta\int_\epsilon^1(\partial_\theta B_\theta)^\top
 (p+\Delta B/\kappa)\,dt.\label{eq:fullgrad}
\end{align}
The full calculation requires the actor input Jacobian and the derivative of the running cost. For the lean update we sample the entire path under $B=B_\theta$ and solve
\begin{equation}\label{eq:lean}
\dot a_t=-A_{B_\beta}(X_t,t)a_t,\qquad a_1=-DQ(X_1).
\end{equation}
The terminal action belongs to the candidate. At every earlier time the reference is evaluated at that candidate state. Its parameters remain fixed throughout. With $\sg$ denoting a stop-gradient operation, the local regression, evaluated on stopped states, is
\begin{equation}\label{eq:reg}
\tfrac12\E_B\int_\epsilon^1\norm{\frac{B_\theta-B_\beta}{\sqrt\kappa}
 +\sqrt\kappa\,\sg(a_t)}^2dt .
\end{equation}
In velocity units the target is $v_\beta-\kappa a_t/2$ with squared-error weight $2/\kappa$. Away from stationarity the resulting semi-gradient can differ from~\eqref{eq:fullgrad}.

\subsection{Why the Reference Suffices at Stationarity}
Write $m_B(X,t)=\E_B[a_t|X_t=X]$. The key observation is that two separate calculations give the same linear operator. Differentiating~\eqref{eq:hjb} in the body frame gives the first line below, whereas conditioning~\eqref{eq:lean} gives the second,
\begin{align}
(\partial_t+\op{B^*})DV&=-A_{B_\beta}DV,\label{eq:dv}\\
(\partial_t+\op B)m_B&=-A_{B_\beta}m_B.\label{eq:mb}
\end{align}
Both terminal values are $-DQ$. Omitting $C(B_\beta)$ from the lean equation would remove the commutator generated by differentiating $B_\beta\cdot DV$. This term is the obstruction illustrated in the introduction.

\begin{theorem}\label{th:lean}
Suppose the hypotheses of Theorem~\ref{th:tilt} hold, $J_{B_\beta}$ is bounded on each finite interval, and~\eqref{eq:dv} and~\eqref{eq:mb} have classical solutions with integrable propagators. Assume bounded values and first spatial derivatives for $DV$ and the stationary conditional means on such intervals. Allow all smooth compactly supported interior drift variations $f$. Then the only drift satisfying
\begin{equation}\label{eq:stationary}
\E_B\int_\epsilon^1\langle f,\Delta B/\kappa+m_B\rangle\,dt=0
\quad\text{for all }f
\end{equation}
is $B^*$ up to occupation-null sets. The result holds locally at the limiting entrance under these assumptions on each finite interval.
\end{theorem}
Appendix~\ref{app:lean} derives the backward equations and proves uniqueness. This result is in function space. A shared network can have a zero parameter gradient when the residual is orthogonal to its available parameter directions. Also, the local characterization avoids requiring a finite integral of the stopped target variance at the singular entrance.

\subsection{Choosing the Trust-Region Multiplier}
Terminal projection gives $\KL(\pi_B\|\pi_\beta)\leq\KL(P_B\|P_\beta)$ for the respective endpoint laws, by the data-processing argument of Dong et al.~\cite[Prop.~1]{trqam}. This argument applies to every measurable endpoint map. Equality at the matched optimum follows from the stronger conditional path identity in Theorem~\ref{th:tilt}. At the matched entrance the dual function and its derivative are
\begin{align}
d(\lambda)&=-\lambda\E_o\log Z(o)-\lambda\delta,\nonumber\\
d'(\lambda)&=\E_o\KL(\pi^*\|\pi_\beta)-\delta.\label{eq:dual}
\end{align}
The exponential-family identity in~\cite[Prop.~2]{trqam} applies to any base probability measure and bounded $Q$. Substituting inverse temperature $1/\lambda$ gives $\partial_\lambda\KL(\pi^*\|\pi_\beta)=-\operatorname{Var}_{\pi^*}(Q)/\lambda^3$. For finite initialization the base measure is the reference endpoint law conditional on $X_\epsilon$. The dual then averages the conditional log normalizer over the prescribed initial law. A positive root of~\eqref{eq:dual} realizes the constraint with equality. For any feasible law its negative expected reward is at least its Lagrangian, which is at least the minimized Lagrangian at that root. This proves constrained optimality in law space. An inactive constraint requires separate treatment at $\lambda=0$.

This improvement concerns the frozen critic. For example, if $\norm{Q-Q_{\rm true}}_\infty\leq e$, the difference between predicted and true improvements at a fixed context is bounded by $2e$ times the endpoint total variation. Pinsker's inequality and data processing bound this error by $e\sqrt{2\KL(P_B\|P_\beta)}$. This argument assumes a uniform critic error bound and the same observation law.
\section{Finite-Step Policy Optimization}\label{sec:grid}
\subsection{Heat-Kernel Transitions}
The continuous characterization leaves two questions for training with a small number of steps. How much relative entropy does a finite change of rotation incur? Which covector should enter the regression when the actor acts through an exponential map? We address both questions for a single evaluation of the candidate drift per interval.

Let $\epsilon=t_0<\cdots<t_K=1$. One choice is $H(t_k)=H(\epsilon)(1-k/K)^2$. On interval $k$, abbreviate $s=t_k$, $t=t_{k+1}$, $h=t-s$, $b=B_\theta(X_k,s)$, $b^0=B_\beta(X_k,s)$, and $\Delta b=b-b^0$. Define
\begin{align}
\alpha&=s/t,\quad L=(t^2-s^2)/(2t),\quad C_E=L/h,\nonumber\\
q_E&=\int_s^t(u/t)^2\nu^2(u)\,du
=\frac{t^2-s^2-2(t^3-s^3)/3}{t^2},\nonumber\\
q_R&=H(s)-H(t).\label{eq:rates}
\end{align}
Holding $v_\theta(X_k,s)$ fixed and integrating the linear Euclidean damping exactly gives
\begin{align}
x_{k+1}&=\alpha x_k+2Lv_{\theta,E}(X_k,s)+\sqrt{q_E}\,\xi_k,\nonumber\\
R_{j,k+1}&=N_{j,k}R_{j,k}\Exp(hb_j),\label{eq:step}
\end{align}
with independent standard Gaussian $\xi_k$ and independent $N_{j,k}$ of Haar density $k_{q_R}$. Both variances are positive on the last interval. The candidate generates $X_K$ by the same rule as every preceding state. The reference supplies $b^0$ at the realized inputs. The Euclidean mean in drift coordinates is $T_E x_k+Lb_E$ with $T_E=\alpha+L/s=1+h^2/(2st)$. This direct state derivative is needed in the backward pass.

\begin{figure}[t]
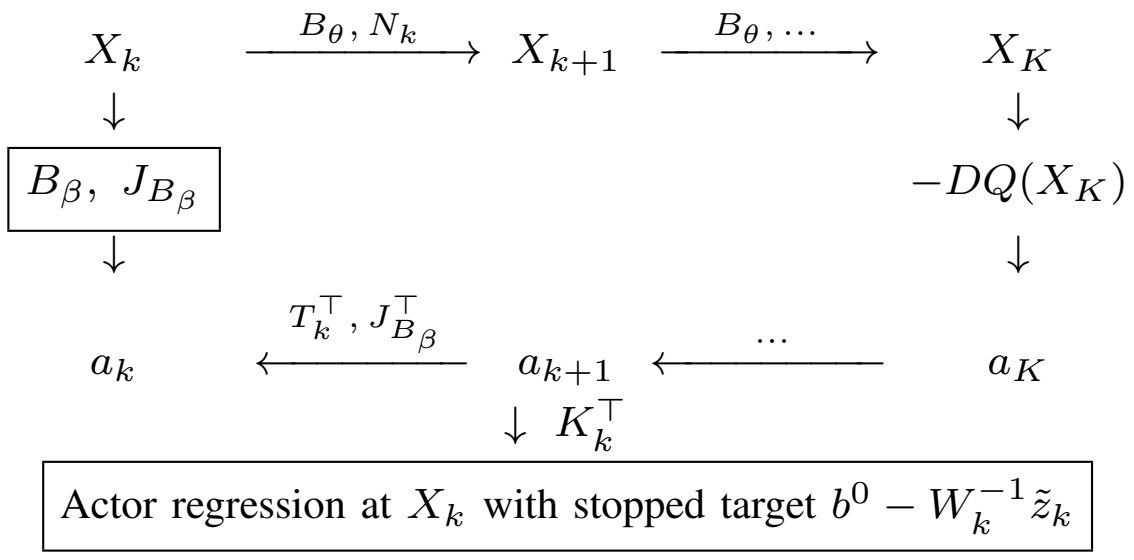

\centering\footnotesize
\setlength{\tabcolsep}{2pt}
\begin{tabular}{ccccc}
$X_k$ & $\xrightarrow{\quad B_\theta,\,N_k\quad}$ & $X_{k+1}$ & $\xrightarrow{\quad B_\theta,\,\ldots\quad}$ & $X_K$\\[2pt]
$\downarrow$ & & & & $\downarrow$\\[2pt]
\fbox{$B_\beta,\ J_{B_\beta}$} & & & & $-DQ(X_K)$\\[2pt]
$\downarrow$ & & & & $\downarrow$\\[2pt]
$a_k$ & $\xleftarrow{\ T_k^\top,\,J_{B_\beta}^\top\ }$ & $a_{k+1}$ & $\xleftarrow{\qquad\cdots\qquad}$ & $a_K$\\[2pt]
& & $\downarrow\ K_k^\top$ & &\\[2pt]
\multicolumn{5}{c}{\fbox{Actor regression at $X_k$ with stopped target $b^0-W_k^{-1}\tilde z_k$}}
\end{tabular}
\caption{One backward step on a candidate trajectory. The frozen reference is evaluated at $X_k$. The covector at $k+1$ supplies both the transported state adjoint and the control derivative $\tilde z_k$. Forward noise is abbreviated by $N_k$.}
\label{fig:flow}
\end{figure}

\subsection{A Computable Path Entropy Bound}
We use the conditional chain rule and the equal-covariance Gaussian formula of~\cite[App.~E]{trqam}. For the Euclidean block, exact integration replaces the Euler mean difference and variance by $L\Delta b_E$ and $q_E I$. On the group, two transitions differ by a translation of a heat kernel. The logarithm of their density ratio need not be affine in the sample. This requires a separate estimate for each rotation.
Set $M_j=R_{j,k}\Exp(hb_j)$ and define $M_j^0$ using $b^0_j$. For normalized Haar measure $\mu_G$, let
\begin{equation}
F_q(U)=\int_{\G} k_q(N)\log\frac{k_q(N)}{k_q(NU)}\,d\mu_G(N).
\end{equation}
Introduce the block diagonal matrix $r_k$ with entries $r_E=q_E/(hC_E^2)$ and $r_R=q_R/h$ broadcast over their respective coordinates.
\begin{proposition}\label{prop:bound}
For the ideal transition~\eqref{eq:step}, the one-step relative entropy $D_k$ at the same input satisfies
\begin{align}
D_k&=\frac{L^2\norm{\Delta b_E}^2}{2q_E}+\sum_j F_{q_R}(M_j(M_j^0)^\top)\nonumber\\
&\leq \tfrac h2\Delta b^\top r_k^{-1}\Delta b=:U_k.\label{eq:bound}
\end{align}
With common initialization, the discrete path entropy is $\E_\theta\sum_k D_k$ and is bounded above by $\E_\theta\sum_k U_k$.
\end{proposition}
Appendix~\ref{app:discrete} proves this bound by translating a group Brownian path. The estimate avoids evaluating two sharply concentrated heat densities at each sample. It applies to exact heat increments. Exponentiating an isotropic Gaussian generally gives a different law. Numerical inverse distribution tables require a separate check of support and density ratios before the same entropy guarantee can be used.

\subsection{Control Derivatives and Finite-Step Matching}
For $\phi_j=hb_j$ and $D_j^{\rm rot}=\Exp(\phi_j)$, define
\begin{align}
T_k&=\operatorname{diag}(T_E I_n,((D_j^{\rm rot})^\top)_{j=1}^m),\nonumber\\
K_k&=\operatorname{diag}(C_E I_n,(J_r(\phi_j))_{j=1}^m),\label{eq:tk}\\
J_r(\phi)&=I-\frac{1-\cos u}{u^2}\widehat\phi
 +\frac{u-\sin u}{u^3}\widehat\phi^2,\quad u=\norm\phi .\nonumber
\end{align}
The scalar coefficients at zero are $1/2$ and $1/6$ by continuity. The map $T_k$ transports an input variation at fixed drift. The map $hK_k$ injects a drift variation into the next state. Both use the candidate increment even when the network derivative in the backward calculation comes from the reference.

Let $W_k=\lambda r_k^{-1}$. The finite objective based on~\eqref{eq:bound} is $J_K=\E_\theta[-Q(X_K)+\lambda\sum_k U_k]$. Starting at $a_K=-DQ(X_K)$, the lean recursion and regression are
\begin{align}
\tilde z_k&=K_k^\top a_{k+1},\qquad
a_k=T_k^\top a_{k+1}+hJ_{B_\beta,k}^\top\tilde z_k,\label{eq:rec}\\
L_K&=\tfrac12\E_\theta\sum_k h\norm{W_k^{1/2}\Delta b+W_k^{-1/2}\sg(\tilde z_k)}^2 .\label{eq:loss}
\end{align}
States, reference outputs, targets, and $\lambda$ are held fixed in this regression. Fig.~\ref{fig:flow} shows why using $a_k$ in place of $\tilde z_k$ changes the update. The former differentiates the input state, whereas the latter differentiates the control per unit time.

\begin{theorem}\label{th:discrete}
For independently perturbable drift functions at each step, positive input densities, and finite derivative moments allowing differentiation under the expectation, the zero set of the semi-gradient of~\eqref{eq:loss} coincides with the stationary set of $J_K$.
\end{theorem}
The proof in Appendix~\ref{app:discrete} uses conditional expectations and also gives the modification for the exact entropy cost. The theorem permits multiple stationary points. In particular a terminal tilt of a heat kernel need not be a translation of that kernel. A one-step example is a uniform input rotation with zero reference drift. Each conditional reference distribution has a fixed maximum density. A nonconstant exponential tilt favoring its center increases the maximum and hence cannot be achieved by translation. The continuous optimality argument therefore does not directly apply to the finite transition family.

\subsection{Training Procedure}
For batch mean $\widehat D_i$ of the pre-update path sums $\sum_k U_k$, we use projected feedback
\begin{align}
\bar D_i&=\gamma\bar D_{i-1}+(1-\gamma)\widehat D_i,\nonumber\\
\lambda_{i+1}&=\operatorname{clip}_{[\lambda_{\min},\lambda_{\max}]}
 (\lambda_i+\eta_\lambda(\bar D_i-\delta)),\label{eq:feedback}
\end{align}
where $0\leq\gamma<1$ and $0<\lambda_{\min}<\lambda_{\max}$. This follows the projected feedback of~\cite[App.~F]{trqam} with smoothing and a bounded positive multiplier. The sign follows from~\eqref{eq:dual}. The multiplier changes the regression weight without altering the diffusion schedule. A sampled and smoothed upper bound provides feedback, with no guarantee of per-update feasibility.

\begin{table}[t]
\centering\footnotesize
\begin{minipage}{\columnwidth}
\hrule\smallskip
\textbf{Algorithm 1}\quad Trust-Region Q-Adjoint Matching on $\M$
\smallskip\hrule\smallskip
\textbf{Input} Frozen $Q$ and reference $v_\beta$ fitted to~\eqref{eq:labels}, observation law, grid, budget, and feedback parameters.\\
\textbf{Initialize} $\theta\gets\beta$, $\lambda_0>0$, $\bar D_{-1}=0$.\\
\textbf{For} each improvement iteration $i$ \textbf{do}
\begin{enumerate}
\setlength{\itemsep}{1pt}
\item Sample contexts and Gaussian--Haar inputs at $t_0=\epsilon$.
\item For $k=0,\ldots,K-1$, evaluate $b,b^0$ on $X_k$. Accumulate $U_k$ and sample $X_{k+1}$ by~\eqref{eq:step} using $b$. Save the candidate states and increments.
\item Differentiate $-Q$ at $X_K$ using additive Euclidean and right-mul\-ti\-pli\-ca\-tive rotational perturbations.
\item For $k=K-1,\ldots,0$, compute $\tilde z_k,a_k$ by~\eqref{eq:rec}. Stop gradients through all targets.
\item Update $\theta$ by a regression step on~\eqref{eq:loss} at $\lambda_i$. Update $\lambda$ by~\eqref{eq:feedback} using the sums from step 2.
\end{enumerate}
\textbf{End for}\quad\textbf{Return} the improved actor.
\smallskip\hrule
\end{minipage}
\end{table}

Algorithm 1 uses one reference input vector--Jacobian product per interval. With $d$ tangent coordinates, the block operations take $O(Kd)$ time and storing the trajectory and targets takes $O(Kd)$ memory per sample, excluding network evaluations and activations. An input derivative through a six-dimensional rotation encoding is evaluated along $R\Exp(\eta)$ at $\eta=0$, including any subsequent differentiable conversion to critic units. This keeps the regression and entropy in the same intrinsic units.

\section{Conclusion}
We extended trust-region Q-adjoint matching to joint Euclidean and rotational actions. The Gaussian and heat-kernel path links the learned reference velocity to the stochastic sampler. Spatial noise removes the stochastic differential from the body variation, while a Lie bracket accounts for the rotation of the frame. The same term appears when differentiating the optimal control equation, which explains why a reference-only adjoint suffices at stationarity. At finite resolution, the right Jacobian maps the next covector to the control used in the regression. If stepwise drifts vary independently, the lean semi-gradient vanishes exactly at stationary points of~$J_K$.

\appendices
\section{Probability Path and Entrance Law}\label{app:path}
\subsection{Heat Kernel and Conditional Regression}
On each factor the left and right translations commute. Consequently $[E_i,F_j]=0$, whereas $[E_i,E_j]=\sum_l\varepsilon_{ijl}E_l$ with $\varepsilon$ the alternating symbol. Both frames preserve Haar volume. Their sums of squares give the same Laplace operator for the bi-invariant metric. Expressing the Laplacian through the spatial fields gives $[D_i,\Delta]=0$ also for each body field. In the product frame $\operatorname{div}b=\sum_i D_i b_i$.

For $\omega=d_G(I,U)$, the heat kernel used in~\eqref{eq:path} is
\begin{equation}\label{eq:series}
k_s(U)=\sum_{l=0}^\infty(2l+1)e^{-l(l+1)s/2}
 \frac{\sin((l+1/2)\omega)}{\sin(\omega/2)} .
\end{equation}
Indeed, in the character expansion of the point mass at identity, the irreducible representation of index $l$ contributes dimension $2l+1$ times its character, the sine ratio in~\eqref{eq:series}. The Laplacian acts on this character with eigenvalue $-l(l+1)$~\cite{yim}. Solving each scalar heat equation gives the displayed multiplier. At zero angle the ratio is $2l+1$. For positive times the kernel is smooth, positive, central, and invariant under inversion. Exponential decay dominates every fixed polynomial in $l$, so $k_s\to1$ uniformly with fixed-order derivatives as $s\to\infty$. To sample an isotropic heat increment one may use a uniform axis and an angle with density $(1-\cos\omega)k_s(\omega)/\pi$ on $[0,\pi]$, obtained by weighting the Haar angle density. Small heat times require accurate evaluation of the concentrated density.

For the Euclidean conditional density, $D_x\log q_t=-(x-ta)/(1-t)^2$. Substitution gives $x/t+\nu^2 D_x\log q_t/2=(a-x)/(1-t)=a-z$. Differentiating $ta+(1-t)z$ gives the same velocity. On a rotation, the heat equation and $H'=-\nu^2$ give $\partial_t k_{H(t)}=-\nu^2\Delta_G k_{H(t)}/2$. Thus the conditional density satisfies $\partial_t q_t=-\operatorname{div}(q_tu)$ with the positive sign in~\eqref{eq:labels}. Integrating over endpoints gives the marginal continuity equation. Squared-error projection onto functions of the current state yields $\E[u|X_t]$. Moving the derivative through the endpoint integral gives~\eqref{eq:velocity}.

\subsection{Proof of Proposition~\ref{prop:path}}
In corruption time $z=-\log t$, start at $A\sim\pi$. Use drift $-x$ on the Euclidean coordinates, zero rotational drift, and variance rate $2(1-e^{-z})$ in each coordinate with spatial rotational noise. The Euclidean mean is $e^{-z}a$ and its scalar variance equals
\begin{equation*}
\int_0^z 2e^{-2(z-r)}(1-e^{-r})\,dr=(1-e^{-z})^2.
\end{equation*}
The accumulated heat time is $2(z-1+e^{-z})=H(t)$. This constructs a Markov process with conditional kernel~\eqref{eq:path}. Per unit of decreasing $t$, its generator is $G=-c\cdot D+\nu^2\Delta/2$. For a smooth compactly supported test function $f$ and $\rho=\rho_{\pi,t}$, Bayes reversal of a short transition gives the increasing-time generator~\cite{reverse}
\begin{align*}
\rho^{-1}\{G^*(\rho f)-fG^*\rho\}
&=(c+\nu^2D\log\rho)\cdot Df+\tfrac12\nu^2\Delta f.
\end{align*}
Here $G^*$ is the volume adjoint. The subtraction comes from expanding the normalizing density of the reversed kernel. The product rule and divergence-free frame give the right side. The drift is $2v_\pi-c$. Since $\rho B_\pi=\rho v_\pi+\nu^2D\rho/2$, the diffusion term cancels the last flux in the forward equation. Uniqueness and the common initial law give identical marginals, and concentration of the kernels at $A$ gives the terminal limit. Replacing the spatial by the body frame preserves the generator and hence the law under weak uniqueness. The matrix It\^o correction is $-\nu^2R$ since $\sum_i\widehat e_i^2=-2I$.

By construction the terminal conditional law is
\begin{equation}\label{eq:bayes}
P_\pi(X_1\in dA|X_t=X)=\frac{q_t(X|A)}{\rho_{\pi,t}(X)}\pi(dA).
\end{equation}
For fixed $X,A$, $q_t(X|A)\to\rho_0(X)>0$. For $t\leq t_0<1$, both the Gaussian peak and the heat kernels are uniformly bounded. Dominated convergence first gives convergence of the denominator, then convergence of the ratio to one in $L^1(\pi)$. For each $A$, pointwise convergence of normalized densities gives convergence of $q_t(\cdot|A)$ in total variation by Scheff\'e's lemma. Integrating this bounded distance over $\pi$ gives the joint statement. Marginalization gives convergence of $\rho_{\pi,t}$ as well.\nobreak\hfill~\IEEEQED

\section{Entropy and Optimal Feedback}\label{app:tilt}
\subsection{Proof of Theorem~\ref{th:tilt}}
Theorem~1 of~\cite{trqam} relates control energy to path relative entropy for Euclidean diffusions with common covariance. We use its change-of-measure argument with the actual variance rate $\nu^2$ in~\eqref{eq:sde}. In our parametrization $\lambda$ multiplies the entropy in the objective, and the sampler retains the same covariance as $\lambda$ changes. The required change of frame follows from
\begin{equation*}
 \nu\sum_i\widehat e_iR_j u_{j,i}=R_j\widehat{\Delta B_j}
 \quad\Longleftrightarrow\quad \nu u_j=R_j\Delta B_j.
\end{equation*}
The change in Brownian drift has components $u_E=\Delta B_E/\nu$ and $u_j=R_j\Delta B_j/\nu$, since $\widehat{R_jv}R_j=R_j\widehat v$. Orthogonality gives $\norm u^2=\norm{\Delta B}^2/\nu^2$. The noise frame is invertible on the interior, so the state path determines its driving innovations. Girsanov's formula~\cite{brownian} gives the log likelihood under the candidate as $\int u^\top dW_B+\int\norm u^2dt/2$. The stochastic integral has mean zero. Finite energy and the true exponential assumption justify the endpoint limit and yield~\eqref{eq:entropy}. Different initial laws add their relative entropy by the chain rule.

Write $\mu_\epsilon$ for the fixed entrance law. Since $\E_\beta[g(X_1)|X_\epsilon]=\psi(X_\epsilon,\epsilon)$, the proposed density defines a law $P^{\rm fix}$ with this entrance. For every competing law $P$ with that marginal,
\begin{align*}
&-\E_PQ+\lambda\KL(P\|P_\beta)\\
&\quad=\lambda\KL(P\|P^{\rm fix})-\lambda\E_{\mu_\epsilon}\log\psi(X_\epsilon,\epsilon).
\end{align*}
Nonnegativity and the equality condition for relative entropy give uniqueness. The Markov property gives $(\partial_t+\op{B_\beta})\psi=0$ and $\psi(\cdot,1)=g$. Applying the generator to $\psi f$ and dividing by $\psi$ adds $\nu^2 D\log\psi\cdot Df$ to the reference generator. This Doob transform gives~\eqref{eq:opt}. The logarithm chain rule gives~\eqref{eq:hjb}, with $\op\beta$ denoting $\op{B_\beta}$. Equivalently, applying It\^o's formula to $V$ and completing the square yields
\begin{equation*}
J_\lambda(B)=\E_{\mu_\epsilon}V(X_\epsilon,\epsilon)+
\E_B\int_\epsilon^1\frac{\norm{\Delta B+\kappa DV}^2}{2\kappa}\,dt .
\end{equation*}

At ideal entrance the likelihood $g(X_1)/Z$ preserves the corruption law conditional on the terminal action. Proposition~\ref{prop:path} applied to $\pi^*$ therefore gives the same limiting entrance. The preceding entropy decomposition with constant $Z$ gives optimality and uniqueness. Equation~\eqref{eq:bayes} implies $\psi=Z\rho_{\pi^*,t}/\rho_{\pi_\beta,t}$, so the transformed drift equals $c+\nu^2D\log\rho_{\pi^*,t}$. This establishes closure under the tilt.

On any restriction $[\epsilon,1]$ the likelihood still depends only on the endpoint. Thus the chain rule gives
\begin{align*}
\KL(\pi^*\|\pi_\beta)&=\KL(\rho_{\pi^*,\epsilon}\|\rho_{\pi_\beta,\epsilon})\\
&\quad+\tfrac12\E_*\int_\epsilon^1\norm{B^*-B_\beta}^2/\nu^2\,dt .
\end{align*}
Bounded $Q$ bounds the entrance density ratio $\psi/Z$ above and away from zero. The first term tends to zero by total variation convergence and the Lipschitz property of the logarithm on this range. Monotone convergence gives the limiting energy. The fixed-entrance optimum started at $\rho_{\pi_\beta,\epsilon}$ and the globally tilted law have the same transitions conditional on $X_\epsilon$. Their terminal total variation is bounded by the initial total variation, which vanishes. The same contraction bounds the additional error of initialization at $\rho_0$.\nobreak\hfill~\IEEEQED
\section{Body Variations and Lean Stationarity}\label{app:lean}
\subsection{Pathwise Differentiation}
For one block, suppress the block index and put $w=(J_B\eta+f)_j$. Differentiation of~\eqref{eq:sde} at fixed spatial noise yields
\begin{align*}
d(\delta R)&=(\delta R\widehat B+R\widehat w)\,dt+
 \nu\sum_i\widehat e_i\delta R\circ dW_i,\\
d(R\widehat\eta)&=(dR)\widehat\eta+R\,d\widehat\eta .
\end{align*}
Subtracting cancels all noise terms and leaves $d\widehat\eta=([\widehat\eta,\widehat B]+\widehat w)dt$. Since $\eta\times B=-B\times\eta$, combining the blocks yields~\eqref{eq:variation}. Fixed body increments would instead contribute commutators with the noise fields. This is why equality of the two state laws alone does not determine the sample derivative.

We have $D\ell_B=(J_B-J_{B_\beta})^\top\Delta B/\kappa$. From~\eqref{eq:variation} and~\eqref{eq:full}, $d(p^\top\eta)/dt=p^\top f-(D\ell_B)^\top\eta$. Integration and the boundary conditions cancel the state variation of the running cost with the corresponding part of the terminal variation. The direct running derivative is $\langle\Delta B/\kappa,f\rangle$. Taking $f=(\partial_\theta B_\theta)\delta\theta$ and exchanging expectation and differentiation gives~\eqref{eq:fullgrad}.

\subsection{Proof of Theorem~\ref{th:lean}}
Put $m=DV$. By the commutator relations of Appendix~\ref{app:path},
\begin{align*}
D_i(B_\beta\cdot m)&=B_\beta\cdot Dm_i+(J_{B_\beta}^\top m)_i
 +(C(B_\beta)m)_i,\\
D_i(\norm m^2/2)&=m\cdot Dm_i,\qquad D_i\Delta V=\Delta m_i.
\end{align*}
\subsubsection{Differentiating in the moving frame}
For a fixed body component $i$, expand the derivative before interchanging any fields. For any vector of components $b$,
\begin{align*}
D_i(b\cdot DV)&=\sum_j (D_i b_j)m_j+\sum_j b_j D_iD_j V\\
&=(J_b^\top m)_i+b\cdot Dm_i+\sum_j b_j[D_i,D_j]V.
\end{align*}
Fields belonging to different factors commute. Within the rotation containing $i$, the last term is $\sum_{jl}\varepsilon_{ijl}b_jm_l=(b\times m)_i$. In contrast, the quadratic term contributes
\begin{align*}
D_i(\norm m^2/2)-m\cdot Dm_i
&=\sum_jm_j[D_i,D_j]V\\
&=\sum_{jl}\varepsilon_{ijl}m_jm_l=0.
\end{align*}
Here $j,l$ in the last sum run over the same rotation. The diffusion term introduces no additional transport. On that block $\Delta_G=\sum_jF_j^2$, hence $[E_i,\Delta_G]=\sum_j([E_i,F_j]F_j+F_j[E_i,F_j])=0$. Differentiation of~\eqref{eq:hjb} now gives
\begin{equation*}
 (\partial_t+\op\beta)m+A_{B_\beta}m=\kappa(m\cdot D)m.
\end{equation*}
Moving the right side into the generator changes its drift to $B_\beta-\kappa m=B^*$. The remaining matrix $A_{B_\beta}$ still depends only on the reference. This separates the policy that generates the path from the field that propagates the covector.

\subsubsection{Conditional mean of the backward covector}

Let $U(t,r)$ map a covector at $r$ back to $t$ under~\eqref{eq:lean}. Composition gives $\partial_rU(t,r)=U(t,r)A_{B_\beta}(X_r,r)$ with $U(t,t)=I$. Conditioning on $X_t$ and using the Markov property gives
\begin{equation*}
m_B(X_t,t)=\E_B[U(t,r)m_B(X_r,r)\mid X_t].
\end{equation*}
To see why the order of multiplication matters, abbreviate $A_r=A_{B_\beta}(X_r,r)$. Composition on the final interval gives $U(t,r+dr)=U(t,r)(I+A_r\,dr)+o(dr)$. The matrices at distinct times may fail to commute. For a classical vector field $y$, It\^o's product rule gives
\begin{align*}
d[U(t,r)y(X_r,r)]&=U(t,r)[(\partial_r+\op B)y+A_ry]dr\\
 &\quad+\nu(r)U(t,r)\sum_i(\mathcal F_i y)dW_{r,i},
\end{align*}
where $\mathcal F_i$ are the Euclidean and spatial noise fields. The propagator has finite variation, so the cross variation vanishes. Applying the conditional identity on $[t,t+h]$, dividing by $h$, and letting $h\downarrow0$ yields~\eqref{eq:mb} for $y=m_B$.

Conversely, for a solution $y$ of~\eqref{eq:mb} the product has zero drift. For a row $v$ of $U$, $\partial_r\norm v^2=2vA_rv^\top\leq 2\norm{J_{B_\beta}}_{\rm op}\norm v^2$ by skew symmetry. The same estimate for arbitrary linear combinations of rows gives $\norm{U(t,r)}_{\rm op}\leq\exp((r-t)\sup\norm{J_{B_\beta}}_{\rm op})$. Localizing and using the stated integrability to pass to the limit yields
\begin{equation*}
y(X,t)=-\E_B[U(t,1)DQ(X_1)\mid X_t=X].
\end{equation*}
This proves uniqueness for the linear equation. With $B=B^*$, $DV$ solves the same equation with the same terminal data, so $m_{B^*}=DV$.

\subsubsection{From the local regression to a unique drift}
Hold the sampled states and covectors fixed and replace the evaluated drift in~\eqref{eq:reg} by $B+sf$. Differentiation at $s=0$ gives the pairing with $\Delta B/\kappa+a_t$. Since $f(X_t,t)$ is measurable given $X_t$, the tower property replaces $a_t$ by $m_B(X_t,t)$ inside this pairing. For $B^*$ the residual vanishes by~\eqref{eq:opt}. For a general stationary drift the residual must satisfy
\begin{equation*}
\int_\epsilon^1\!\int_{\M}\rho_{B,t}(X) f^\top(\Delta B/\kappa+m_B)\,d\mu(X)\,dt=0,
\end{equation*}
where $\mu$ is product volume. Choosing one component of $f$ at a time gives zero distributional residual weighted by the occupation density.

Conversely, using the positive occupation density in~\eqref{eq:stationary} and testing all compactly supported variations gives $B=B_\beta-\kappa m_B$ almost everywhere. For two stationary means $m_1,m_2$ with corresponding drifts $B_1,B_2$, set $w=m_1-m_2$. Subtraction yields
\begin{equation*}
(\partial_t+\op{B_1})w=(-A_{B_\beta}+\kappa J_{m_2})w,\quad w(\cdot,1)=0.
\end{equation*}
Indeed, the drift difference $B_1-B_2=-\kappa w$ gives $(\op{B_1}-\op{B_2})m_2=-\kappa J_{m_2}w$. On $[\epsilon,1]$ set $L=\sup(\norm{J_{B_\beta}}_{\rm op}+\kappa\norm{J_{m_2}}_{\rm op})<\infty$. Applying It\^o's rule to the squared difference gives
\begin{align*}
(\partial_t+\op{B_1})\norm w^2
&=2w^\top(-A_{B_\beta}+\kappa J_{m_2})w\\
&\quad+\nu^2\sum_i\norm{D_iw}^2\geq-2L\norm w^2.
\end{align*}
Thus $e^{2Lr}\norm{w(X_r,r)}^2$ is a submartingale along $B_1$ after localization. Bounded $w$ permits removal of the stopping times. Its conditional expectation at time $1$ is zero, forcing $w(X,t)=0$ for every starting pair $(X,t)$. This gives $B_1=B_2$. The estimate is needed separately on each finite interval, with no uniform bound on $L$ as $\epsilon\downarrow0$.\nobreak\hfill~\IEEEQED

\subsection{Endpoint Integrability}
Consider a single rotation, a Haar reference, and smooth nonconstant $Q$. Then $B_\beta=0$ and $a_t=-DQ(X_1)$ for every $t$. At the reference, the squared target in~\eqref{eq:reg} has expected value $\kappa\E_\beta\norm{DQ}^2$. Its integral diverges at zero. At $B^*$ the residual variance is $\kappa\E_*\norm{a_t-m_{B^*}}^2$. The limiting conditional mean is zero since $\int D_i e^{Q/\lambda}d\mu_G=0$. Joint total variation convergence in Proposition~\ref{prop:path} and bounded $DQ$ give convergence of the conditional mean to zero in $L^1$, hence in $L^2$ by boundedness. The conditional variance averaged over the state tends to $\E_*\norm{DQ}^2>0$. The integral again diverges.

For a stopped rollout law and target one may drop the additive $\kappa\norm{a_t}^2/2$ and use the local integrand $\norm{\Delta B}^2/(2\kappa)+\langle\Delta B,a_t\rangle$. This preserves the local derivative if both terms are absolutely integrable. At the opposite endpoint a nonzero limiting drift discrepancy can also give infinite control energy. For example, $\Delta B=2(1-t)f$ with bounded $f$ suffices for integrability there because $\norm{\Delta B}^2/(2\nu^2)=t(1-t)\norm f^2$. A generic network need not obey this scaling.

\section{Finite-Step Entropy and Adjoints}\label{app:discrete}
\subsection{Proof of Proposition~\ref{prop:bound}}
Multiplying the Euclidean stochastic equation by time gives $d(ux_u)=2uv_{\theta,E}\,du+u\nu(u)\,dW_u$ with frozen velocity. Integrating gives~\eqref{eq:rates} and~\eqref{eq:step}. The two conditional Gaussian means differ by $L\Delta b_E$ and the covariances agree. On a rotation the transition density at $Y$ is $k_{q_R}(YM_j^\top)$. Substituting $Y=NM_j$ gives the ratio in $F_{q_R}$. Conditional independence adds the component entropies, and the Markov chain rule adds their expected values over steps.

Choose $\zeta$ with $\Exp(\zeta)=U$ and $\norm\zeta=d_G(I,U)$. For group Brownian motion $G_r$ starting at identity with spatial noise and unit variance, $Y_r=G_r\Exp(r\zeta/q)$ has additional constant body drift $\zeta/q$ on $[0,q]$. The path entropy from the drift change is $\norm\zeta^2/(2q)$. The terminal entropy of $G_qU$ relative to $G_q$ is $F_q(U)$ by right translation. Data processing yields $F_q(U)\leq d_G(I,U)^2/(2q)$.

Differentiating the exponential by variation of constants gives its body-coordinate differential
\begin{equation*}
J_r(\phi)=\int_0^1\Exp(-u\phi)\,du.
\end{equation*}
Integration of Rodrigues' formula gives~\eqref{eq:tk}. This average of rotations has operator norm at most one. Integrating the differential along the straight segment from $hb_j^0$ to $hb_j$ and using bi-invariance therefore gives $d_G(M_j,M_j^0)\leq h\norm{\Delta b_j}$. Substituting both variance rates proves~\eqref{eq:bound}.\nobreak\hfill~\IEEEQED

\subsection{Step Derivatives}
Let $R(\sigma)=R\Exp(\sigma\eta)$ and $b(\sigma)=b+\sigma w+o(\sigma)$, where $w=(J_{B_\theta,k}\eta+f_k)_j$ for the block under consideration. Put $Y(\sigma)=NR(\sigma)\Exp(hb(\sigma))$ and $D=\Exp(hb)$. Differentiating the exponential using variation of constants yields
\begin{align*}
D^\top\left.\frac{d}{d\sigma}\Exp(hb(\sigma))\right|_{0}
 &=h\int_0^1\Exp(-uhb)\widehat w\Exp(uhb)\,du\\
 &=h\widehat{J_r(hb)w}.
\end{align*}
Equation~\eqref{eq:transport} supplies the other derivative, so $Y(0)^\top Y'(0)=D^\top\widehat\eta D+h\widehat{J_r(hb)w}$. In the Euclidean block, differentiating $T_E x+Lb_E$ gives $T_E\eta_E+Lw_E$. Using $b_E=2v_E-x/s$ reduces the direct coefficient to $T_E-L/s=\alpha$, as required by the velocity form of~\eqref{eq:step}.
The fixed factor $N$ leaves a body perturbation unchanged because $NR\Exp(\eta)=(NR)\Exp(\eta)$. Moving this perturbation through the drift factor $D^{\rm rot}$ gives $(D^{\rm rot})^\top\eta$ by conjugation. Differentiating the exponential and the Euclidean mean with a direct drift perturbation $f_k$ gives
\begin{equation*}
\eta_{k+1}=(T_k+hK_kJ_{B_\theta,k})\eta_k+hK_k f_k .
\end{equation*}
On compact interior intervals $T_k=I-hC(b)+O(h^2)$, $K_k=I+O(h)$, and both rates tend to $\nu^2(s)$. In the backward recursion $C(b)$ uses the candidate, whereas the continuous lean equation uses $C(B_\beta)$. Their difference acting on the stationary conditional mean vanishes when $b-b^0=-\kappa m_B$, since $C(m_B)m_B=0$. In general the recursions need not agree away from stationarity. We establish the finite-step result independently.

\subsection{Proof of Theorem~\ref{th:discrete}}
Consider a cost $c_k(b,b^0)$ with derivatives $c_1,c_0$ in its first and second arguments. Both $\lambda U_k$ and $\lambda D_k$ have this form, since conjugation invariance removes the common rotation in $F_q$. Differentiating $-Q(X_K)+\sum_k c_k$ and telescoping $p_{k+1}^\top\eta_{k+1}-p_k^\top\eta_k$ gives, with $p_K=-DQ(X_K)$,
\begin{align*}
G^p_k&=hK_k^\top p_{k+1}+c_1,\\
p_k&=T_k^\top p_{k+1}+J_{B_\theta,k}^\top G^p_k+J_{B_\beta,k}^\top c_0,\\
\delta J&=\E_\theta\sum_k f_k^\top G^p_k .
\end{align*}
For the quadratic cost $c_1=-c_0=hW_k\Delta b$. In this case $p_k=(T_k+hK_kJ_{B_\theta,k})^\top p_{k+1}+h(J_{B_\theta,k}-J_{B_\beta,k})^\top W_k\Delta b$. The local derivative of~\eqref{eq:loss} replaces $p_{k+1}$ in $G^p_k$ with $a_{k+1}$, giving $G^a_k$.

Write $\E_k[\cdot]=\E[\cdot\mid X_k]$. Independent variations of each $f_k(X_k)$ imply that full stationarity is equivalent to $\E_kG^p_k=0$ for every $k$. The analogous lean criterion is $\E_kG^a_k=0$. Assume either criterion throughout the grid. Set $d_k=p_k-a_k$ and note that $d_K=0$. Suppose $\E_{k+1}d_{k+1}=0$. Both covectors at $k+1$ depend only on the suffix starting there. By the Markov property,
\begin{align*}
\E_k d_{k+1}&=\E_k\big[\E[d_{k+1}\mid X_k,X_{k+1}]\big]\\
&=\E_k\big[\E_{k+1}d_{k+1}\big]=0.
\end{align*}
In particular, $\E_k(G^p_k-G^a_k)=hK_k^\top\E_kd_{k+1}=0$. Both conditional residuals vanish because one of them vanishes by hypothesis. For the quadratic cost, subtracting~\eqref{eq:rec} from the full recursion gives
\begin{equation*}
d_k=T_k^\top d_{k+1}+J_{B_\theta,k}^\top G^p_k-J_{B_\beta,k}^\top G^a_k .
\end{equation*}
Every matrix multiplying the three random vectors is measurable given $X_k$. Conditional expectation yields $\E_kd_k=0$, completing the induction in either direction. A shared parameter perturbation ties the test directions across steps, so a zero parameter gradient need not imply the separate conditional equations.\nobreak\hfill~\IEEEQED

For the exact cost $\lambda D_k$, retain $c_0,c_1$ and use $a_k=T_k^\top a_{k+1}+J_{B_\beta,k}^\top c_0$ with the same terminal value. The same induction applies because the full recursion differs only by the actor Jacobian term and the transported difference. Its stopped local objective is $h\langle b,\sg(K_k^\top a_{k+1})\rangle+c_k(b,b^0)$. This alternative requires derivatives of the exact entropy and is separate from Algorithm 1.
\IEEEtriggeratref{13}
\bibliographystyle{IEEEtran}
\bibliography{references}
\end{document}